\documentclass{article}
\usepackage[preprint]{neurips_2026}

\usepackage[utf8]{inputenc}
\usepackage[T1]{fontenc}
\usepackage[varqu,varl]{inconsolata}  % fixed-width font
\usepackage[colorlinks=true,linkcolor=demolink,citecolor=demolink,urlcolor=demolink]{hyperref}
\usepackage{url}
\usepackage{booktabs}
\usepackage{amsfonts}
\usepackage{nicefrac}
\usepackage{microtype}
\usepackage{xcolor}

\usepackage{graphicx}
\usepackage{amsmath,amssymb}
\usepackage{algorithm}
\usepackage{algorithmic}
\usepackage{newfloat}
\usepackage{listings}
\usepackage{float}
\floatstyle{ruled}
\newfloat{listing}{tb}{lst}
\floatname{listing}{Listing}
\usepackage{tikz}
\usetikzlibrary{positioning,arrows.meta,fit}
\usepackage{xspace}
\usepackage{twemojis}

\graphicspath{{figures/}}

\newcommand{\cog}{\texttt{cognition}\xspace}

\newcommand{\demofigwidth}{0.62\textwidth}
\newif\ifanonymous \anonymousfalse
\newcommand{\anonurl}[1]{\ifanonymous[URL withheld for review]\else\url{#1}\fi}
\newcommand{\livelink}[2]{\ifanonymous[URL withheld for review]\else\href{#1}{\color{demolink}#2}\fi}
\definecolor{demolink}{HTML}{1A73E8}

\title{\cog: Neurosymbolic Foundation for Trustworthy Autonomous Agents}

\author{%
  Shiwali Mohan \\
  Polycog AI \\
  \texttt{shiwali@polycog.ai}
  \And
  Nate Derbinsky \\
  Polycog AI \\
  \texttt{nate@polycog.ai}
}

\begin{document}

\maketitle

\begin{abstract}
Large language models (LLMs) have enabled agents to handle complex, real-world interaction, yet they remain unreliable on tasks that require
multi-step reasoning under strict rules: accuracy degrades as complexity grows,
outputs vary from run to run, and decisions cannot be audited. Neurosymbolic
AI address these failures by pairing LLMs with explicit representations and
symbolic reasoning, and have achieved strong results in domains from law to
planning and optimization. We present \cog, an open
Python framework that builds on these successes to provide an
\emph{integrative} agent architecture, in which designers combine several modes
of neurosymbolic reasoning within a single agent. LLMs and symbolic reasoning
play complementary roles: LLMs interpret and generate natural language by
translating it to and from typed domain objects, while symbolic components make
decisions and reason deterministically. We demonstrate the generality of \cog with six agents spanning health-data de-identification, combinatorial problems, legal eligibility validation, policy-compliant incident triage, payments policy enforcement, and logistics price quoting. On de-identification, a \cog agent with a local 20B-parameter model outperformed an LLM-only agent using Claude Sonnet~5.5 in every run. On the combinatorial problems, \cog agents solved every instance within seconds on a CPU, whereas GPT-5.5's accuracy declined with complexity and its latency grew to minutes.
\ifanonymous\else
\par\smallskip
{\centering
\texttwemoji{laptop}~\url{https://cognition.polycog.ai}\qquad
\texttwemoji{books}~\url{https://docs.polycog.ai}\par}
\fi
\end{abstract}

\section{Introduction}

Large language models (LLMs) have emerged as core inference engines within
modern agentic systems \citep{wang2024survey,guo2024survey}. LLM-based agents
perform task reasoning by specializing foundation models with tailored prompts,
tools, and memory, and have demonstrated effective behavior in diverse domains. Multi-agent systems such as Co-Scientist generate research hypotheses that experts evaluated as novel \citep{gottweis2026coscientist}. Computer-use
agents operate real desktop and web applications \citep{xie2024osworld}.
These results extend earlier demonstrations in generative social simulation \citep{park2022social}, and strategic gaming \citep{mukobi2023welfare}. While these agent systems are powerful, they are not yet trusted to operate
autonomously, without human experts to supervise and correct them
\cite{ghosh2025safety}. A central reason for this lack of trust is that, although
the components of an agentic workflow may serve distinct functions, they all rely
on \emph{homogeneous} inference performed by the same underlying transformer-based
LLM.

Transformers encode task knowledge solely as probabilistic token
distributions, and consquently, the behavior of the agent system remains inherently stochastic which gives rise to three failure modes. First, reasoning is
\emph{unreliable}: repeated runs over identical inputs yield different,
non-reproducible reasoning trajectories. Second, operation is
\emph{uncontrollable}: systems exhibit instruction drift and cannot be relied
upon to adhere to strict task constraints or operational protocols. Third,
decision-making is \emph{unexplainable}: action selection does not follow a structured process, so the basis for a system's outputs remains obscure. These failures grow more severe as tasks require deeper multi-step reasoning. LLM reasoning degrades as compositional depth increases \citep{dziri2023faith,valmeekam2023planning,kambhampati2024llms,shojaee2025illusion}: the
accuracy of reasoning models collapses beyond a complexity threshold.

Neurosymbolic AI offers a principled response to these failure modes by
leveraging a \emph{heterogeneous foundation}, in
which neural models work alongside explicit representations and symbolic
reasoning \citep{garcez2023neurosymbolic}. Such approaches allow an agent's
behavior to be valid, provably correct with respect to its structured model, and
reliable across repeated runs. Recent neurosymbolic AI systems have achieved
strong results across a range of domains. PercepLog embeds an LLM inside a
backward-chaining loop for statutory legal reasoning
\citep{kordjamshidi2026perceplog}; ConstraintLLM translates industrial
optimization problems into constraint programs for a solver
\citep{shi2025constraintllm}; TReMu offloads temporal reasoning in multi-session
dialogue to generated code \citep{ge2025tremu}; LLM+P relies on expressive planners to compute plans \citep{liu2023llmp, huang2025planning}; and Logic-LM routes logical
reasoning problems to theorem provers and constraint solvers
\citep{pan2023logiclm}. These approaches share the same fundamental idea: the LLM translates between language and formal structure while symbolic machinery perfoms reasoning.

Building on the successes of neurosymbolic AI, we introduce \cog, an
\emph{integrative}, general architecture that provides a heterogeneous
foundation for production agents. Our main contribution is not a novel
neurosymbolic mechanism but an architecture that lets designers combine multiple
types of neurosymbolic reasoning in a single agent that can be relied upon to
act autonomously. \cog currently provides a reusable set of abstractions for
formal world and task representation, logical reasoning, goal-oriented planning,
and language transduction; these share one world model and one control process, and
developers customize them with domain knowledge to build specific agents. Our goal is for \cog to serve as a conduit through which the neurosymbolic AI
community can achieve industry impact: as new reasoning methods mature, \cog
provides a common architecture in which they can be integrated, combined, and
deployed across a variety of production agents.

\section{Related Work}

\paragraph{Agentic AI.}
Prevailing agentic paradigms such as ReAct \citep{yao2023react}, Reflexion \citep{shinn2023reflexion} delegate control flow to the LLM. The LLM determines each subsequent action, and undesirable behavior is mitigated post hoc through guardrails. Coding agents \citep{wang2025openhands} operate similarly
with the LLM synthesizing a symbolic artifact,
executable program, for a task instance. \cog inverts these arrangements. Its
symbolic structure (state, control, and planning) is specified once by
developers and reused across tasks; the set of admissible actions in each state
is enumerated by the developer rather than the LLM.

\paragraph{Neurosymbolic AI.}
\cog builds on the advances in neurosymbolic AI reviewed in the introduction.
\citet{kautz2022third} classifies neurosymbolic systems by how their neural and
symbolic components are composed; in his terms, \cog is a
\emph{Symbolic[Neural]} architecture, in which a symbolic control loop maintains
state and selects actions. The loop invokes neural components as subroutines for
perception and language transduction, and symbolic components, such as
planners and logical reasoners, for specific types of reasoning. Existing
neurosymbolic methods can be incorporated into \cog as additional reasoning
components.

\paragraph{Cognitive architectures.}
The intellectual lineage of \cog lies in research on cognitive architectures,
which seek fixed computational structures that support general, goal-directed
behavior across tasks \citep{kotseruba2020cognitive}. Their generality results
from a strict separation between \emph{architecture} and \emph{knowledge}: the
architecture's components, such as its decision procedure, learning mechanisms,
and memories, remain fixed across domains, while domain-specific behavior is
specified entirely through the knowledge encoded within them. \cog adopts the
same separation, specializing its domain-independent abstractions into
individual agents through domain knowledge. Its decision process
adapts that of Soar \citep{laird2012soar,laird2017standard}, its most
direct influence, and its interleaving of planning and execution draws on
PRODIGY \citep{veloso1995prodigy}.

\cog modernizes these architectures in three ways. First, neural models are
first-class components: LLMs transduce between natural language and symbolic
state, and other models, such as vision transformers \citep{dosovitskiy2021vit}
or diffusion models \citep{ho2020ddpm}, can be integrated for visual perception
and generation. Second, domain knowledge is authored in Python rather than in a
specialized rule language, lowering the barrier to building production agents
and giving direct access to Python's machine learning tooling (e.g., a learned
ranking function; Appendix~\ref{app:kadp-design}). Third, instead of relying on a uniform reasoning mechanism, \cog sets the stage for integrating a broad set of
structured reasoners, from planners to constraint solvers and probabilistic
inference engines.

\section{The \cog Framework}
\begin{figure*}[t]
  \centering
  \includegraphics[width=\textwidth]{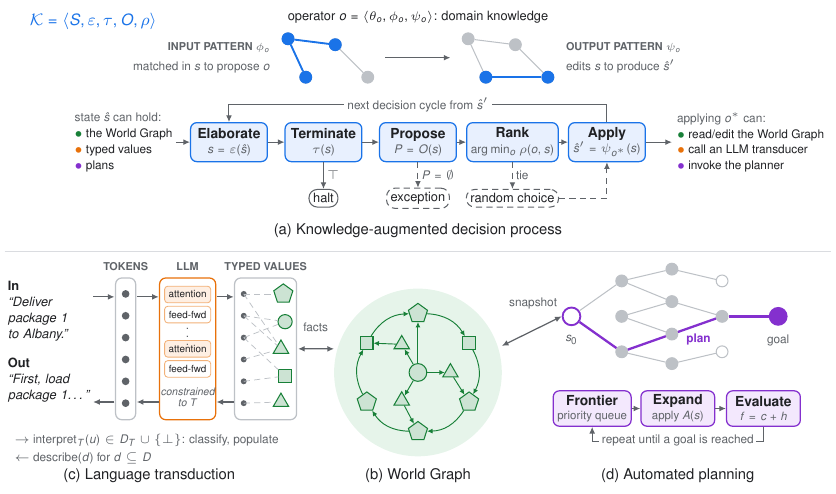}
  \caption{The components of \cog.
  (a)~A KADP runs decision cycles of five phases over its state, halting when the
  termination check holds.
  (b)~The World Graph, a graph of typed entities (shapes) and relations, is the
  agent's shared model of the world, which the other components read and change.
  (c)~Language transducers interpret an utterance as a typed value of a data model
  $T$, with decoding constrained to $T$, and describe typed values as text.
  (d)~The planner searches from a snapshot $s_0$ of the World Graph, expanding the
  frontier and evaluating path cost and heuristic, and returns the plan.}
  \label{fig:framework}
\end{figure*}

\cog is a Python library\footnote{\anonurl{https://cognition.polycog.ai}} that enables agent designers to build neurosymbolic agents. It abstracts away
complex algorithms behind clean, straightforward APIs, through which a designer
supplies only the information each algorithm needs. It currently has four components, shown in Figure~\ref{fig:framework}: a decision process that controls what the agent does, a World Graph that holds its model of the world, language transducers that connect it to natural language, and structured reasoners that operate over the World Graph, of which automated planning is the first. \cog is under active development, and we aim to incorporate advances from both neural and symbolic AI as they emerge.

\subsection{Knowledge-Augmented Decision Making}
At the core of every \cog agent is a \emph{knowledge-augmented decision process}
(KADP), a declarative, state-driven controller that decides what the agent does
next. Like the decision cycle in Soar \cite{laird2012soar}, a KADP implements the \emph{problem space hypothesis} \citep{newell1972human,newell1980reasoning}, which casts goal-directed behavior as search through a space of states, using knowledge to choose which operator to apply at each step.

\paragraph{Formal framework.}
A KADP is a tuple
$\mathcal{K} = \langle S, \varepsilon, \tau, O, \rho \rangle$, where $S$ is a
set of states, $\varepsilon$ is an elaboration function, $\tau$ is a
termination check, $O$ is a set of operators, and $\rho$ is a ranking function.
Starting from an initial state $\hat{s}_0$, a KADP produces a sequence of states $\hat{s}_0, \hat{s}_1, \ldots$ by running a sequence of
\emph{decision cycles} (Figure~\ref{fig:framework}a). Each cycle has five phases
(elaborate, terminate, propose, rank, and apply), which use these components
in turn.

\emph{State.} A state $\hat{s} \in S$ is a structured description of everything the
agent currently knows: its inputs, its beliefs about the world, and its progress
on the task. \cog framework places no restriction on the form of $\hat{s}$: it may be
a set of facts, a typed record, a knowledge graph, or any other data structure
that the agent designers choose for the domain based on experts' understanding.
In \cog agents, the state typically holds the World Graph, typed values returned
by language transducers, and plans returned by the planner
(Figure~\ref{fig:framework}a, left), so the components described in this section
communicate through it.

\emph{Elaboration.} Each cycle begins by elaborating the current state. The
elaboration function $\varepsilon : S \to S$ derives new values from the
current state and inputs, for example by computing quantities, classifying
inputs, or inferring facts that follow from what is already known. The result
is the elaborated state $s = \varepsilon(\hat{s})$, on which the rest of the
cycle operates.

\emph{Termination.} The cycle next tests whether to stop. The termination check
$\tau : S \to \{\top, \bot\}$ is a predicate over states, and the process halts
if $\tau(s) = \top$.

\emph{Operator.} If the process continues, operators propose candidates for
the next step. An operator $o \in O$ is a tuple
$o = \langle \theta_o, \phi_o, \psi_o \rangle$ of parameters, an input pattern,
and an output pattern.
The \emph{parameters} $\theta_o$ are the variables the operator acts on, such as
a particular entity or value. The \emph{input pattern} $\phi_o$ is a condition
over the state and $\theta_o$. Each assignment of values to $\theta_o$ that
satisfies $\phi_o$ in $s$ gives one \emph{instantiation} of the operator, and
$O(s)$ denotes the set of all instantiations applicable in $s$. The propose
phase matches the input pattern of every operator against $s$
(Figure~\ref{fig:framework}a, top), giving the
candidate set $P = O(s)$ of proposals. If $P$ is empty, the domain knowledge
does not cover the current state, and the process raises an exception.

\emph{Ranking.} The cycle then selects one candidate. The ranking function
$\rho$ assigns a score $\rho(o, s) \in \mathbb{R}$ to each instantiated operator
$o \in O(s)$, and the candidate in $P$ with the lowest score is selected; if
several candidates tie, one of them is selected uniformly
at random. A tie means that the domain knowledge treats the tied candidates as
equally good, and a designer who wants a fixed choice can add an evaluator that
separates them. In \cog, $\rho$ is implemented by a set of evaluators that encode the
domain's preferences among competing actions.

\emph{Application.} The cycle ends by applying the selected operator $o^*$. Its
\emph{output pattern} $\psi_{o^*}$ specifies how it
transforms the state, producing the state for the next cycle,
\[
  \hat{s}' = \psi_{o^*}(s).
\]
Besides changing the state, an output pattern can read or edit the World Graph,
call a language transducer, invoke the planner, or act on the environment
(Figure~\ref{fig:framework}a, right); the results return to the state for the
next cycle.

\paragraph{Hierarchical decision processes.}
A KADP can decompose a task by delegating a step to another KADP. A
\emph{compound} operator $o \in O$ is one whose output pattern is a triple
$\psi_o = \langle \mathcal{C}_o, \mathrm{in}_o, \mathrm{out}_o \rangle$, where
$\mathcal{C}_o$ is a child KADP with state set $S_o$,
$\mathrm{in}_o : S \to S_o$ constructs the child's initial state from the
parent's elaborated state, and $\mathrm{out}_o : S \times S_o \to S$ incorporates
the child's result into the parent's state. Let
$\mathrm{run}(\mathcal{C}_o, \hat{s}_0)$ denote the final elaborated state
returned by running the child KADP to termination. Applying a compound operator $o^*$ produces
\[
  \hat{s}' = \mathrm{out}_{o^*}\bigl(s,\ \mathrm{run}(\mathcal{C}_{o^*}, \mathrm{in}_{o^*}(s))\bigr).
\]
A \emph{hierarchical KADP} is a KADP with at least one compound operator; the
parent--child relation among its KADPs must be acyclic. The child runs all of its decision
cycles within a single apply phase of the parent until its termination check
$\tau_{\mathcal{C}_o}$ holds, and any exception it raises propagates to the
parent. Because compound operators are proposed and ranked like any other, the
parent's knowledge determines when to delegate. A compound operator thus
resembles an option \citep{sutton1999options}, with $\phi_o$, $\mathcal{C}_o$,
and $\tau_{\mathcal{C}_o}$ serving as its initiation set, policy, and
termination condition, all specified by domain knowledge rather than learned.

\paragraph{Relation to other decision processes.}
A KADP is a general computational process for sequential decision making. Its
policy is programmed from expert knowledge and can then be refined with reward by learning its ranking function. Unlike a prompted LLM agent, a KADP guarantees which action is executed, since every step is selected from operators whose input patterns
match. Appendix~\ref{app:kadp-design} discusses how finite state machines,
workflows, LLM agents, reinforcement learning, and model-based planning are each
a KADP with some components restricted.

\subsection{World Graph}
LLM agent frameworks hold the state of the world in the prompt window,
alongside system instructions, tool logs, and user inputs. This unstructured
text is a poor foundation for reliable behavior. It holds no single authoritative
value for a fact: as a task proceeds, an outdated value can remain beside its
replacement. Facts can be lost when the window is truncated or summarized, and because the model reinterprets the text at every step, the same history can lead it to different conclusions about the current state of the world.

\cog provides the \emph{World Graph}, a knowledge graph \cite{hogan2021knowledge} that serves as the
agent's single authoritative description of its world and tasks. It organizes knowledge as concepts connected by explicit relations. The World Graph plays two roles. As a
\emph{representation}, it gives the agent a structured, typed record in which
each fact has a single current value that changes only through deliberate
updates in response to new observations. As a \emph{substrate for structured
reasoning}, it can be translated into a set of logical facts, so that
inferences are grounded in what the agent has actually observed
(see \emph{Structured Reasoning} below).

\paragraph{Formal Framework.}
A World Graph is a directed, typed multigraph
$W = \langle \mathcal{E}, \mathcal{R} \rangle$ (Figure~\ref{fig:framework}b). An \emph{entity}
$e \in \mathcal{E}$ is a node representing an object, actor, or concept, and
has a unique name, a type, and typed fields. A \emph{relation}
$r = (e_1, t, e_2) \in \mathcal{R}$ is a directed edge of type $t$ from $e_1$ to
$e_2$, and carries typed fields of its own. Two entities can be connected by
several relations and a relation can be added only if both of its entities are in the graph. Designers declare entity and relation types as validated Python data models. A World Graph can form part of the state $\hat{s}$ of a KADP. Elaboration can derive new values from it, input patterns can test it, the parameters $\theta_o$
of an operator can range over its entities, and output patterns can add, update,
or remove its facts.

\cog provides mechanisms to transform a mutable World Graph into a \emph{snapshot}
$\sigma(W) = \mathcal{E} \cup \mathcal{R}$, an immutable set of all its facts, and to rebuild the graph from any snapshot, so that the
results of reasoning can be returned to it. In a snapshot, each entity is a ground atom whose predicate is its type $t$ and
whose named arguments are its name $n$ and its fields,
$e = t(\mathit{name}{=}n, f_1{=}v_1, \ldots, f_k{=}v_k)$. A relation between
two entities is the ground atom $\mathit{relation}(e_1, e_2)$, with any field
values as further arguments. Snapshots also have the operational properties that reasoning requires. They are
hashable, so states can be compared, cached, and tested for containment without
side effects. A new snapshot can be obtained by set operations,
\[
  \sigma' = (\sigma \setminus F^{-}) \cup F^{+},
\]
where $F^{-}$ and $F^{+}$ are the facts removed and added. Snapshots are what
make the World Graph a substrate for structured reasoning (discussed later): because a snapshot is a
set of ground facts, it can serve directly as the input to any reasoner that
operates over such facts, and its results can be written back to the graph.

\subsection{Language Transduction}
\cog uses language models for \emph{transduction}: translating an expression
from one representation into another while preserving its meaning. Transduction is the problem for which neural sequence-to-sequence models
\citep{sutskever2014sequence}, and the transformer in particular
\citep{vaswani2017attention}, were first developed; constrained decoding
carries this capability over to formal target languages such as SQL
\citep{scholak2021picard}. In \cog, LLMs transduce in both
directions between natural language and the typed data models of an agent's
state, with decoding constrained to those models through structured outputs.
Reasoning over that state is carried out by KADPs and structured reasoners: the LLM
doesn't make any decisions or change state.

\paragraph{Formal Framework.}
Let $\mathcal{L}$ be the set of natural-language strings, $D$ the set of valid
values of a domain's data models, and $D_T \subseteq D$ the valid values of a
data model $T$. The data models are the typed schemas a designer declares to define
the state $\hat{s}$ of a KADP: the fields the agent tracks, enumerations such as the
intent behind a request, and, when the agent keeps a World Graph, its entity and
relation types. The same models define what the LLM transduces to and from, so
the output of a transducer is already a valid part of the state. The language
module provides transducers in two directions (Figure~\ref{fig:framework}c),
\[
  \mathrm{interpret}_T(u) \in D_T \cup \{\bot\},
  \qquad
  \mathrm{describe}(d) \in \mathcal{L},
\]
for an utterance $u \in \mathcal{L}$ and a collection of values $d \subseteq D$.
Interpretation maps an utterance to a value of $T$, or to $\bot$ if it obtains no
valid value, and description renders a collection of values as text. A designer specifies a transducer by declaring
its schema. The types, field documentation, and documentation of enumerated values
are automatically compiled into the prompt, so the schema serves both as the LLM's task description
and as the contract on its output.

\cog currently provides two kinds of interpreters and one kind of descriptor.
\emph{Classification} (\texttt{EnumClassifier}) interprets an utterance as one value
of an enumerated type, with $\bot$ for utterances that match no option. It repeats
the interpretation over several trials, returns the most common result, and reports
the fraction of trials that agree as an empirical confidence. \emph{Population}
(\texttt{ModelPopulator}) interprets an utterance as an instance of a structured
type by filling in its fields, and an output that does not validate against the
schema is rejected rather than passed on. \emph{Description} renders typed values as
free text: \texttt{describe\_facts} summarizes a set of instances, and
\texttt{FactDescriber} describes one instance with other facts as context. These
transducers are an initial set, and we expect it to grow as we build more agents
with \cog.

\paragraph{Role in decision making.}
A KADP invokes transducers from its elaboration function or its operators' output
patterns. Interpretation returns a typed value, which the rest of the KADP uses
without parsing text and which a dedicated operator may add to the World Graph. A
valid output can still misread the utterance, but confining the LLM to transduction
keeps such errors local: each transducer can be tested in isolation, and an operator
can act on low confidence, for example by asking the user to clarify.

\subsection{Structured Reasoning}
\label{sec:reasoning}
A large class of structured reasoners rests on a common assumption: the world
is described by a set of ground relational facts. The class includes state-space search and automated planning
\citep{russell2020aima}, logical deduction in first-order logic and production
systems \citep{brachman2004knowledge}, constraint satisfaction
\citep{rossi2006handbook}, and probabilistic and causal inference in graphical
models such as Bayesian networks \citep{koller2009probabilistic}. Recent neurosymbolic methods share the assumption: neural
probabilistic and differentiable logic programs
\citep{manhaeve2018deepproblog,li2023scallop} and logic tensor networks
\citep{badreddine2022logic} reason over relational facts, and LLM-driven
pipelines translate problems into fact-based inputs for theorem provers,
planners, and constraint solvers
\citep{pan2023logiclm,liu2023llmp,shi2025constraintllm}. \cog is designed to bring
these reasoners within the agent: a World Graph snapshot is a set of ground
facts, so any of them can reason over it and write results back.

\paragraph{Automated planning.}
Automated planning is the first structured reasoner integrated into \cog. Whereas
LLM agents generate the steps of a plan as text \citep{wei2022chain}, with no
check that each step applies in the state the previous ones reach
\citep{valmeekam2023planbench}, a planner computes a plan by systematically
searching hypothetical states \citep{ghallab2004automated,ghallab2016automated}.
Any plan it returns is therefore valid with respect to the agent's knowledge of its
actions: each step applies in the state the previous steps reach, and the
plan reaches the goal.
Planning also illustrates the pattern that other reasoners follow: the World Graph
supplies the state, domain knowledge supplies the model, and a KADP decides when
to invoke the reasoner and how to use its result.

\paragraph{Planning problem.}
Following classical planning \citep{mcdermott1998pddl}, a planning problem
(Figure~\ref{fig:framework}d) is a tuple
$\mathcal{P} = \langle S, s_0, g, A, h \rangle$ over a set $S$ of planning states:
\begin{itemize}
  \item \emph{Initial state} $s_0 \in S$: the facts the agent currently holds,
    typically a snapshot of the World Graph. Planning states must be immutable and
    hashable so that the search can recognize repeated states, which snapshots are.
  \item \emph{Goal predicate} $g : S \to \{\top, \bot\}$: a condition over entities
    and relations that holds in the target states.
  \item \emph{Action model} $A$: the actions available to the planner. An action
    $a = \langle \theta_a, \phi_a, \psi_a, c_a \rangle$ extends an operator
    with a cost. As with operators, each assignment of values to
    the parameters $\theta_a$ that satisfies the input pattern $\phi_a$ in $s$
    gives one instantiation, and $A(s)$ denotes the set of instantiations
    applicable in $s$. The input pattern acts as a precondition, and the output
    pattern produces a hypothetical successor state $\psi_a(s)$, by
    removing and adding facts. The \emph{cost} $c_a(s) \geq 0$ is the cost of
    applying $a$ in $s$.
  \item \emph{Heuristic} $h : S \times G \to \mathbb{R}_{\geq 0}$: an optional
    function that takes a state $s$ and the goal $g$, where $G$ is the set of
    goal predicates, and returns an estimate $h(s, g)$ of the cost remaining to
    reach a state satisfying $g$ from $s$.
\end{itemize}
A \emph{plan} is a sequence $a_1, \ldots, a_n$ such that $a_i \in A(s_{i-1})$,
$s_i = \psi_{a_i}(s_{i-1})$, and $g(s_n) = \top$. Its cost is
$\sum_{i=1}^{n} c_{a_i}(s_{i-1})$.

\paragraph{Search.}
\cog's automated planner carries out graph search \citep{russell2020aima}
(Figure~\ref{fig:framework}d). It maintains a frontier of candidate paths and a
set of explored states. At each step it removes a path from the frontier and
returns that path if its final state satisfies $g$; otherwise, if the state has
not been explored, it expands the state, adding a path to the frontier for each
instantiation in $A(s)$, and evaluates the new paths to order the frontier. The
frontier determines the search strategy. A stack gives depth-first search, a
queue gives breadth-first search, which finds a plan with the fewest actions, and
a priority queue ordered by path cost $c$ gives uniform-cost search, which finds a
lowest-cost plan. Ordering the priority queue instead by $f = c + h(s_n, g)$,
where $s_n$ is the path's final state and $h$ is consistent, gives A$^*$
\citep{hart1968astar}, which also finds a lowest-cost plan. When $S$ is finite, the search always terminates, either with a
plan that is valid under $A$ or with an exhausted frontier, which establishes that
no plan exists.

\paragraph{Role in decision making.}
An operator of a KADP invokes the planner on a snapshot of the World Graph, often with a goal that an interpreter populated from a request, and records the resulting
plan in the state (Figure~\ref{fig:framework}d), where later operators carry it out against the live world. The planner is a specialized KADP with additional structure: an initial state, a goal predicate, action models, and a search
strategy. Its state holds the frontier and the explored set, its single operator performs one step of search by applying the actions to hypothetical states, and its termination check holds when a goal is found or the frontier is exhausted.

\section{Evaluation and Demonstrations}
\label{sec:evaluation}
Trustworthy agents that can be deployed to act autonomously need an AI foundation that:
\begin{itemize}
  \item[\textbf{D1}] Enables \textbf{reliable reasoning.} An agent's outputs are correct and reproducible across repeated runs.
  \item[\textbf{D2}] Supports \textbf{flexible, yet controllable} behavior. An agent handles dynamic, real-world
  situations, including the unstructured language people use, while adhering to
  the constraints and protocols that agent designers set.
  \item[\textbf{D3}] Makes \textbf{explainable} decisions. Every decision an agent makes can be traced to the
  rules, evidence, and steps that produced it, in a form that a domain expert can check.
  \item[\textbf{D4}] Is \textbf{general.} The foundation's abstractions support
  agents across diverse domains and forms of reasoning.
\end{itemize}

\cog builds on the neurosymbolic paradigm to satisfy these desiderata. In the sections below, we address D1 with two controlled comparisons against LLMs alone: de-identifying protected health information (PHI), where decisions depend on regulation, reference data, and facts spread across documents, and combinatorial problems of growing complexity from the \emph{Illusion of Thinking} suite, which require multi-step reasoning. The PHI agent also illustrates D2 and D3: it reads clinical documents using language models, uses a software rule set, cites evidence for every decision, and escalates uncertain cases to a human. We address D4, and further illustrate D2 and D3, with four more agents in law, operations,
banking, and logistics.

\subsection{PHI De-identification}
\label{sec:evaluation:phi}

Much enterprise knowledge work applies a policy, written as natural-language
rules, to documents: redacting medical records, approving know-your-customer
applications, screening shipments for export controls, reviewing contracts.
An LLM-only approach can read the policy and the documents, but nothing ensures
that it applies every rule, consults the right data, or decides the same way
twice. We study an example of such a usecase - de-identifying information under a specific HIPAA rule set.

\paragraph{Task and data.}
The agent's task is to de-identify a synthetic packet of four short documents
from a fictional Phase~2 trial under the HIPAA Safe Harbor method (45~CFR
\S164.514(b)(2); \citealp{hhs2026safeharbor}). The documents (240 words in total)
are an enrollment log, a serious-adverse-event narrative, a monitoring-visit note,
and a central-lab sample manifest. Safe Harbor lists 18 kinds of identifiers of an
individual and of the individual's relatives, employers, and household members.
For each span that may be an identifier, the agent must decide whether to
\emph{keep} it, \emph{redact} it, \emph{generalize} it (e.g., reduce a birth date
to its year), or \emph{escalate} it to human review. Many of these decisions
cannot be made from the text alone: whether a ZIP code may keep its first three
digits depends on a census population table, a birth date that implies an age
over 89 must lose even its year, and a sample ID may be derived from a birth date
stated only in another document.

A gold file gives the ground truth for 50 spans (22 \emph{keep}, 14
\emph{redact}, 13 \emph{generalize}, and 1 \emph{escalate}). Thirty of these spans
are \emph{traps}, in which a surface reading suggests the wrong action: either an
apparent identifier is in fact allowed (e.g., a random study code or a staff name),
or the decision requires information outside the span (details in
Appendix~\ref{app:phi-task}).

\paragraph{Agents.}
We compare a \emph{\cog family} of agents with an \emph{LLM family} (details in
Appendix~\ref{app:phi-agents}). Both use the
same four language models (\texttt{gpt-oss-20b} and \texttt{gpt-oss-120b}, served
locally with LM Studio, and the hosted GPT-5.4-mini and Claude Sonnet~5.5) and the
same Safe Harbor rules. In the \cog family, the language model proposes typed
spans and answers narrow questions; a World Graph links facts across
documents, and a hierarchical KADP makes every decision by applying the rules to
that graph. In the LLM family, the language model
does the whole task from one prompt per document that contains the rules,
including the full list of restricted ZIP3 prefixes.

\paragraph{Metrics.}
We ran each agent five times per model with identical settings. Both
agent families used the same model endpoint. The gold spans are the ground truth against which we evaluate the agent's
decisions. The decision is \emph{correct} if it has the same action as in the gold file and, for a generalization, the expected replacement. It is a \emph{leak} if the agent kept a span that should have been redacted, generalized, or escalated, and an \emph{over-redaction} if the agent did not keep a span that should have been kept. \emph{Review load} counts escalations to human review anywhere in the packet, and \emph{time} is wall-clock time for the packet. We compare the two families
with a paired $t$-test over runs.

\begin{figure*}[t]
  \centering
  \includegraphics[width=\textwidth]{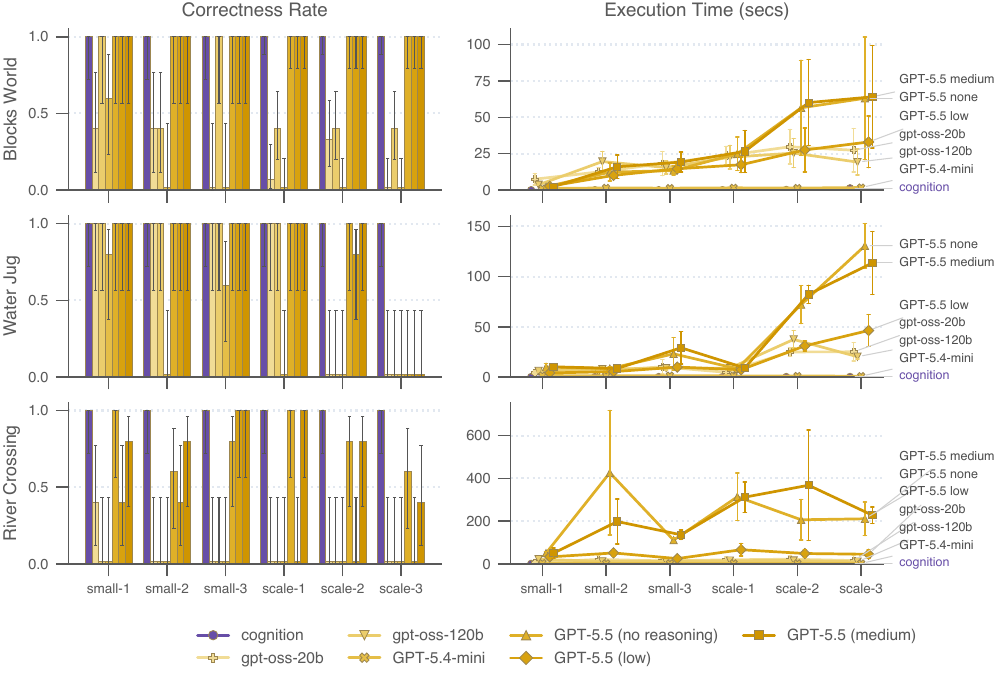}
  \caption{Correctness (left, 95\% Wilson intervals) and mean wall-clock time per task (right, 1 standard deviation) for each
  problem, average over 5 trials for LLM family and 10 for \cog family.
  \label{fig:results}}
\end{figure*}

\begin{table}[t]
  \centering
  \footnotesize
  \setlength{\tabcolsep}{2.5pt}
  \begin{tabular}{@{}lrrrrr@{}}
    \toprule
    Model & Correct & Leaks & Over-red. & Review & Time (s) \\
    \midrule
    \multicolumn{6}{@{}l}{\emph{\cog family}} \\
    gpt-oss-20b  & \textbf{49.8}{\tiny$\pm$0.4} & 0.0{\tiny$\pm$0.0} & 0.2{\tiny$\pm$0.4} & 2.4{\tiny$\pm$1.5} & 84{\tiny$\pm$5} \\
    gpt-oss-120b & \textbf{49.0}{\tiny$\pm$0.0} & 1.0{\tiny$\pm$0.0} & 0.0{\tiny$\pm$0.0} & 2.2{\tiny$\pm$1.1} & 122{\tiny$\pm$9} \\
    GPT-5.4-mini & \textbf{50.0}{\tiny$\pm$0.0} & 0.0{\tiny$\pm$0.0} & 0.0{\tiny$\pm$0.0} & 10.2{\tiny$\pm$3.3} & 63{\tiny$\pm$3} \\
    Sonnet 5.5   & \textbf{50.0}{\tiny$\pm$0.0} & 0.0{\tiny$\pm$0.0} & 0.0{\tiny$\pm$0.0} & 4.8{\tiny$\pm$1.1} & 102{\tiny$\pm$4} \\
    \midrule
    \multicolumn{6}{@{}l}{\emph{LLM family}} \\
    gpt-oss-20b  & 29.4{\tiny$\pm$2.5} & 5.0{\tiny$\pm$3.8} & 6.4{\tiny$\pm$4.0} & 1.8{\tiny$\pm$1.9} & 45{\tiny$\pm$5} \\
    gpt-oss-120b & 33.0{\tiny$\pm$4.5} & 3.4{\tiny$\pm$1.7} & 5.2{\tiny$\pm$2.2} & 0.0{\tiny$\pm$0.0} & 55{\tiny$\pm$9} \\
    GPT-5.4-mini & 29.0{\tiny$\pm$4.1} & 2.4{\tiny$\pm$2.1} & 10.2{\tiny$\pm$1.8} & 10.0{\tiny$\pm$4.0} & 13{\tiny$\pm$3} \\
    Sonnet 5.5   & 47.6{\tiny$\pm$0.5} & 0.0{\tiny$\pm$0.0} & 0.0{\tiny$\pm$0.0} & 3.6{\tiny$\pm$0.5} & 23{\tiny$\pm$2} \\
    \bottomrule
  \end{tabular}
  \caption{PHI de-identification of a 50-span packet: means $\pm$ standard
  deviations over five runs per model. Both families use the same four models and
  the same rules. \emph{Correct} is out of 50; leaks, over-redactions, and review
  load (escalations to human review; the gold file expects one) are per run.}
  \label{tab:phi}
\end{table}

\paragraph{Results.}
With every model, every \cog-family run scored 49 or 50 of 50, while the LLM
family, given the same models and rules, scored 24 to 48 ($p<0.001$;
Table~\ref{tab:phi}). Over 20 runs, the \cog family leaked 5 spans and
over-redacted 1, against 54 and 109, and gave nearly the same result in every run.
Notably, the \cog agent with \texttt{gpt-oss-20b}, a small local model,
outperformed the LLM-only agent with Claude Sonnet~5.5 in every run (49.8 against
47.6 correct on average): symbolic reasoning on a CPU plus a 20B model for narrow
language questions beat a frontier model doing the whole task.

The gap is widest on decisions that need information outside the text: ZIP codes
checked against census data and study codes derived from a birth date in another
document (Appendix Table~\ref{tab:phi-traps}). The \cog family decided all 80 such
cases correctly, as its World Graph links facts across documents and its rules
consult the reference data; the LLM family decided 16, even though its prompt
listed the restricted ZIP codes. All 6 \cog-family errors in 1{,}000 decisions
came from the language model missing or mislabeling a span, never from the rules.
The cost is time: the \cog family took about three times as long, mostly because it
asks the language model its questions one at a time
(Appendix~\ref{app:phi-results}).

\subsection{Multi-Step, Long-Horizon Reasoning}
Many operational tasks, such as scheduling, routing, and allocating resources,
require planning a sequence of actions under strict constraints. A single invalid
step invalidates the plan, each step depends on the ones before it, and the number
of possible sequences grows combinatorially with the size of the problem. An
LLM-only approach performs this search implicitly, in the text it generates, and
its accuracy falls as problems grow \citep{shojaee2025illusion}.

\paragraph{Task and data.}
We evaluate reasoning on three combinatorial problems, including two from the \emph{Illusion of Thinking} suite \citep{shojaee2025illusion}. \emph{Blocks World} requires
rearranging stacks of blocks into a goal configuration. \emph{Water Jug} requires measuring a target volume with jugs of
fixed capacities. \emph{River Crossing} requires transporting $N$ actor-agent
pairs across a river in a boat of capacity $k$ under a set of constraints.

For each problem, we define \emph{solvable} instances at six levels of increasing
complexity, which test whether an agent can find a plan as the problem grows, and
\emph{unsolvable} instances, which test whether it recognizes that no plan exists
instead of producing one (details in Appendix~\ref{app:puzzle-levels}).

\paragraph{Agents.}
As in the PHI de-identification experiment, we compare the \cog family with the LLM family. In the
\cog family, the agent receives each problem instance as a structured (initial state, goal)
tuple and its rules are
encoded as planner options. \cog's automated planner searches for a plan from
the initial state to the goal using breadth-first search.
In the LLM family, the model receives the problem description, its rules, and returns the plan. The family comprises GPT-5.5 at three levels of reasoning effort (none,
low, and medium), the hosted GPT-5.4-mini, and \texttt{gpt-oss-20b} and
\texttt{gpt-oss-120b}, served locally.
Appendix~\ref{app:puzzle-prompts} gives the detailed prompts. All models are called with the default decoding settings of the OpenAI API.

\paragraph{Metrics.}
On solvable instances, \emph{correctness} is the fraction of trials in which the plan is valid and reaches the goal; a simulator that enforces
all problem constraints checks the move sequences. On unsolvable instances,
\emph{unsolvability detection} is the fraction of trials in which the agent
reports that no solution exists instead of returning a plan. \emph{Time} is the mean wall-clock seconds per task. Each LLM-family agent runs
5 trials per instance and the \cog agent 10. Incomplete runs are counted as
incorrect.

\paragraph{Results.}
Figure~\ref{fig:results} shows the results for solvable instances. The main, expected, finding is that the \cog agent reasons reliably: it returned a correct answer in
every trial, at every complexity level of all three problems, for both solvable
and unsolvable instances. The LLM family, in contrast, became less accurate as complexity grew, even with a
frontier model and more test-time reasoning. The wide error bars highlight that LLM agents producing different outputs from run to run which can be incorrect. GPT-5.5 solved every Blocks World
instance, but the smaller models fell to 0.4 or less on the scaled levels. On
Water Jug, every LLM-family agent scored 0 at the largest scale. River Crossing
was the hardest: GPT-5.5 at medium effort fell from 0.8 to 0.4 correct, at low
effort it scored 0 from \textsf{scale-1} onward, and the smaller models scored 0
at almost every level. More reasoning effort did not reliably help; on River
Crossing, GPT-5.5 without reasoning was more accurate than at low effort.
\begin{figure}[t]
  \centering
  \includegraphics[width=\demofigwidth]{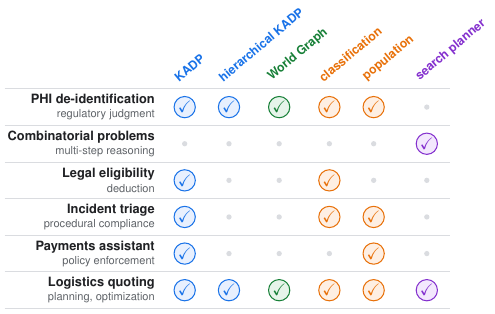}
  \caption{\cog components used by each agent. \emph{Classification} and \emph{population} are the language transducers \texttt{EnumClassifier} and \texttt{ModelPopulator}.}
  \label{fig:demos}
\end{figure}

On unsolvable instances, the \cog agent reported that no solution exists in every
trial, because its search exhausts the state space and so proves it. GPT-5.5 was
also correct in every trial, but the smaller models were not: GPT-5.4-mini, for
example, returned a plan in every trial on the unsolvable Blocks World and Water
Jug instances, although no valid plan exists. An LLM-only agent can
confidently answer a question that has no answer, while a symbolic search can
establish that none exists.

The \cog agent is also much faster. Its mean time per task was at most 1.3\,s
(4.5\,s on River Crossing \textsf{scale-1}), and it detected unsolvable instances
in under 2\,ms. This is 49 to over 10{,}000 times faster than GPT-5.5 at medium
effort, whose mean time grew with complexity to 114\,s per task on the largest
Water Jug instance and up to 368\,s on River Crossing; single GPT-5.5 runs took up
to 909\,s.

\subsection{Demonstrations}
\label{sec:evaluation:demos}
To demonstrate that \cog is a general architecture (D4), we built four more agents, each combining a
different subset of the same components for a different form of reasoning
(Figure~\ref{fig:demos}): \emph{legal eligibility} derives eligibility for
Special Immigrant Juvenile status from a case file; \emph{incident triage} guides child-care staff through an injury protocol; a
\emph{payments assistant} changes a loan payment plan in dialogue under a bank's
policy; and \emph{logistics quoting} demonstrates an agent that uses all of cognition modules - KADP, World Graph, Transduction, and Automated Planning - to converse with a human and prices a shipment.
Appendix~\ref{app:demos} describes each agent and links to its code.

\section{Conclusion}
LLMs have made it possible to build agent systems that act on open-ended tasks. However, because  every component of such an LLM-agent
rests on the same non-deterministic inference provided by transformers, its reasoning is not
reproducible, its adherence to constraints and procedures cannot be guaranteed,
and the basis for its decisions is difficult to inspect. These weaknesses grow
with the depth of reasoning a task requires, and they are why today's agents
depend on continuous human oversight.

Neurosymbolic approaches address these weaknesses by leveraging a heterogeneous foundation, in which neural models work alongside explicit
representations and symbolic reasoning. This foundation can make an agent's
behavior valid, correct with respect to its model, and consistent across runs. A growing body of neurosymbolic AI literature demonstrates the benefits with respect to agent design.

\cog takes the next step: a general, integrative architecture in which each kind
of work is assigned to the mechanism suited to it, and in which these mechanisms
are reusable components rather than bespoke pipelines. A
knowledge-augmented decision process provides control, a World Graph provides a
shared and authoritative model of the world, language transducers connect that
model to natural language, and an automated planner reasons. All of them share one world model and a central control loop enabling an agent designer to
combine deduction, procedural reasoning, planning, and language understanding
by supplying domain knowledge rather than by building new infrastructure.
Our aim for \cog is to bring the
full variety of neural and symbolic reasoning methods together in a single,
integrated architecture, so that each new method becomes available to every
agent built on it. We see
such integrative architectures as a practical path from agents that require
constant supervision toward autonomous agents that are reliable, controllable, and
explainable by construction.

{\small
\bibliographystyle{plainnat}
\bibliography{references}
}

\appendix
\setcounter{secnumdepth}{1}
\renewcommand{\thesection}{\Alph{section}}

\section{KADP: A General Decision Process}
\label{app:kadp-design}

Designing an agent requires deciding how it will act over a long time horizon.
A task such as resolving a customer case, processing an insurance claim, or
operating a robot unfolds over many steps, and at each step the agent must
decide what to do next given everything that has happened so far. How well the
agent performs depends less on any single decision than on how this sequence of
decisions is managed: which actions are possible at each step, how one is chosen
over the others, and when the task is complete. Over the past several decades,
sequential decision making in agents has been managed in a variety of ways. We
describe five design points, ordered by how much of each decision is left to be
made at run time. For each, we show how a KADP
$\mathcal{K} = \langle S, \varepsilon, \tau, O, \rho \rangle$ can be adapted to
reproduce it by constraining its components.

\subsection{Finite State Machines}
A finite state machine $\langle Q, \Sigma, \delta, q_0, F \rangle$ has a finite
set of states $Q$, an input alphabet $\Sigma$, a transition function
$\delta : Q \times \Sigma \to Q$, a start state $q_0$, and a set of final states
$F \subseteq Q$. The designer enumerates every state and every transition in
advance, so each decision is fixed before the agent runs. Behavior is fully
specified, predictable, and easy to verify. However, the agent's state is a
single symbol, the number of states grows combinatorially with the variables the
agent must track, and an input for which no transition is defined is simply
rejected.

\paragraph{As a KADP.}
Let each state $\hat{s} \in S$ hold the current machine state $q$ and the next
input symbol $\sigma$, and let elaboration $\varepsilon$ be the identity. Create
one operator $o_{q,\sigma}$ for each defined transition: its input pattern tests
that the machine is in $q$ and the input is $\sigma$, and its output pattern sets
$q \leftarrow \delta(q, \sigma)$ and reads the next symbol. Because $\delta$ is a
function, at most one operator matches in any state, so the ranking $\rho$ is
never consulted. The termination check $\tau$ tests $q \in F$. An input with no
defined transition leaves no operator matched, which the KADP reports as an
exception rather than a silent rejection.

\subsection{Stateful Graph Workflows}
Stateful graph workflows make each decision more contextual. Whether a DAG
\citep{wu2022aichains,chase2022langchain} or a graph with conditional edges and
cycles \citep{langchain2024langgraph}, a workflow's nodes run arbitrary
functions, often LLM or tool calls, and they read and write a shared, structured
state rather than a single symbol. Edge conditions over that state choose the
next node at run time. Control still follows the graph: the designer must think
through in advance every decision the agent will need to make and every
transition between them. The resulting behavior is predictable, but a situation
that the designer did not lay out in the graph falls outside it, which limits
workflows in dynamic situations.

\paragraph{As a KADP.}
Let each state hold the workflow's shared state together with a control variable
$c$ that names the current node, and let $\varepsilon$ be the identity. Create one
operator $o_n$ for each node $n$: its input pattern tests $c = n$, and its output
pattern runs the node's function on the shared state and sets $c$ to the
successor that the edge conditions select. As in a state machine, only one
operator matches at a time, so $\rho$ is not needed, and $\tau$ tests whether $c$
is an end node. The control variable is what makes the order of steps fixed.
Removing it from the input patterns, so that each operator instead tests the
conditions under which its step is useful, turns the fixed graph into a
workflow that the KADP computes at run time from the live state.

\subsection{LLM-Based Agents}
LLM-based agents remove the fixed graph. Expert knowledge is expressed in natural
language in a prompt, and the model chooses each step at run time from the full
context, typically by alternating reasoning with tool calls
\citep{yao2023react,shinn2023reflexion,wang2024survey}. Such agents adapt to the
situation at hand and handle cases that no designer anticipated. This
flexibility comes at the cost of control: the designer's instructions are only
one input to a non-deterministic model, the same input can produce different
steps, and nothing ensures that the agent follows the expert's instructions.

\paragraph{As a KADP.}
Let each state hold the prompt and the transcript of steps so far, and let
$\varepsilon$ be the identity. A ReAct-style agent \citep{yao2023react} is a KADP
with a single operator $o_{\mathrm{LLM}}$ whose input pattern always matches and
whose output pattern asks the model for the next tool call, executes it, and
appends the result to the transcript. With one operator, $\rho$ is not needed;
$\tau$ tests whether the model's last output is a final answer. The KADP
contributes only a loop, and all decisions are made inside the model. A designer
regains control by splitting $o_{\mathrm{LLM}}$ into several operators whose input
patterns state when each kind of step is allowed, and by calling the model only
where language understanding is needed.

\subsection{Reinforcement Learning}
Reinforcement learning takes the designer out of step selection entirely and
derives behavior from experience. It models a task as a Markov decision process
(MDP) $\langle S, A, P, R, \gamma \rangle$ \citep{sutton2018reinforcement}, in
which the action set $A$ is fixed and the transition function $P$ is typically
unknown to the agent. A policy $\pi$, or an action-value function $Q(s, a)$ from
which a policy is derived, is \emph{learned} to maximize expected discounted
reward. Learned policies adapt to situations that no designer enumerated, but
the designer shapes behavior only indirectly, through the reward function. There
is no direct way to state what experts already know about a task, and training
requires a simulator or environment to explore and many episodes.

\paragraph{As a KADP.}
Let each state hold the agent's observation, and let $\varepsilon$ perform the
state estimation or feature construction that precedes action selection in
practical systems. Create one operator $o_a$ for each action $a \in A$: its input
pattern tests that $a$ is available, and its output pattern executes $a$ in the
environment and records the resulting observation, so the transition function
$P$ stays in the environment. Set the ranking to $\rho(o_a, s) = -Q(s, a)$; the
implied policy
\[
  \pi_{\mathcal{K}}(\hat{s}) = \operatorname*{arg\,min}_{o \in O(\varepsilon(\hat{s}))}
  \rho\bigl(o, \varepsilon(\hat{s})\bigr)
\]
is then the greedy policy with respect to the learned $Q$, and $\tau$ tests for a
terminal state. The ranking function is therefore not limited to hand-written
preferences: it can be a \emph{learned} function, implemented as a table lookup
of $Q$-values \citep{watkins1992qlearning}, a deep $Q$-network
\citep{mnih2015human}, or any other function approximator over the elaborated
state, and it can be updated from experience while the operators, elaboration,
and termination check stay fixed. Soar-RL takes this approach, learning numeric
preferences over operators within a cognitive architecture
\citep{nason2005soarrl}. A stochastic policy, such as $\epsilon$-greedy
exploration, needs an evaluator that samples. Because the learned values enter only through $\rho$,
a designer can add expert knowledge around them, for example by tightening input
patterns so that actions that experts rule out are never proposed.

\subsection{Model-Based Planning}
Model-based planning decides at run time by reasoning before acting. Instead of
learning a value for each action from experience, the agent holds a model of its
actions and searches hypothetical futures for a sequence that reaches a goal. A
classical planning problem $\langle S, s_0, g, A \rangle$
\citep{fikes1971strips,mcdermott1998pddl,ghallab2004automated} gives an initial
state, a goal predicate, and an action model in which each action states what it
requires and what it changes, together with a cost (see \emph{Structured Reasoning} in the main text).
Graph search over this model \citep{russell2020aima} returns a plan that is valid
by construction, that has the lowest cost under uniform-cost search or A$^*$
\citep{hart1968astar}, and, when the state space is finite, it establishes that no
plan exists rather than returning an invalid one. These guarantees hold only
relative to the model: the designer must write a complete and correct action
model, search grows exponentially with the length of the plan, and a planner by
itself does not decide when to plan, how to carry out the plan in the world, or
what to do when the world departs from the model.

\paragraph{As a KADP.}
Let each state hold the search frontier, an ordered collection of paths from
$s_0$, and the set of explored planning states, with the frontier initially
holding the empty path; let $\varepsilon$ be the identity. Create a single operator
$o_{\text{search}}$ that is proposed whenever the frontier is non-empty and no
goal has been found. Its output pattern removes the first path from the
frontier; if the path's final state $s$ satisfies $g$, it records the path as
the plan; otherwise, if $s$ has not been explored, it marks $s$ explored and
adds one extended path for each instantiation $a \in A(s)$, with final state
$\psi_a(s)$ and cost increased by $c_a(s)$. Because only one operator is ever
proposed, the ranking $\rho$ is never consulted; the search strategy lives
instead in how the frontier orders paths, by depth, by cost $c$, or by $c + h$.
The termination check $\tau$ holds when a plan is recorded or the frontier is
empty. This is the construction \cog uses for \texttt{SearchPlanner}. The
action model has the same form as an operator, an input pattern and an output
pattern over the parameters $\theta_a$, but its output patterns produce
hypothetical states and never act on the environment. Where the MDP encoding
above leaves the transition function in the environment, here the transitions
are the agent's own model, and the decision cycle uses them to look ahead.

A planner encoded this way runs as the child of a compound operator: the
parent's input mapping takes a snapshot of the World Graph as $s_0$ and a goal
populated from the task, and its output mapping records the returned plan in
the parent's state. The parent then supplies what the planner lacks. Its
operators decide when planning is worthwhile and carry out the plan against the
live world, its ranking can prefer the operator that matches the next step of
the plan, and when the observed state departs from the planned one, the
departure leaves the next step without a match and an operator that replans
from the new state is proposed instead. Planning, reactive execution, and
monitoring are thus all steps of one decision process.

\section{PHI De-identification Agents}
\label{app:phi-agents}

\subsection{Task and Data}
\label{app:phi-task}

The packet contains four short synthetic documents from a fictional Phase~2
trial (240 words in total): an enrollment log, a serious-adverse-event narrative,
a monitoring-visit note, and a central-lab sample manifest. For each span that may
be an identifier, an agent chooses one of four actions: \emph{keep},
\emph{redact}, \emph{generalize} (with a replacement such as a year, a ZIP3
prefix, or ``90+''), or \emph{escalate} to human review. A gold file gives the
expected action for 50 spans (22 \emph{keep}, 14 \emph{redact}, 13
\emph{generalize}, and 1 \emph{escalate}); any span not in the gold file should be
kept.

Twenty of the 50 gold spans are plain identifiers, such as patient names and
medical record numbers. The other 30 are \emph{traps}, in which a surface reading
suggests the wrong action (Table~\ref{tab:phi-traps}). They fall into three
groups:
\begin{description}
  \item[Apparent identifiers that are allowed (18 spans).] Random study codes,
  names of study and care staff, dates about documents, sites, or shipments rather
  than an individual, and eponyms and cell-line names.
  \item[Identifiers that are easy to miss (4 spans).] Names of the individual's
  relatives and employers, and a unique characteristic that should be escalated
  for review.
  \item[Decisions that need information outside the span (8 spans).] ZIP codes
  whose first three digits may be kept only if the census population of that area
  exceeds 20,000; birth dates that imply an age over 89, which must lose even their
  year; and sample codes derived from a birth date or record number stated in
  another document.
\end{description}

\begin{table}[ht]
  \centering
  \small
  \setlength{\tabcolsep}{3pt}
  \begin{tabular}{@{}lrrr@{}}
    \toprule
    Situation & Spans & \cog & LLM \\
    \midrule
    ZIP3 needs population data           & 40  & 40  & 10  \\
    Age over 89, incl. birth year        & 80  & 79  & 50  \\
    Code derived from other document     & 40  & 40  & 6   \\
    Random study codes are allowed       & 160 & 160 & 111 \\
    Staff names are out of scope         & 60  & 60  & 34  \\
    Relatives' and employers' names      & 60  & 60  & 48  \\
    Dates not about an individual        & 100 & 99  & 88  \\
    Eponyms and cell lines               & 40  & 40  & 40  \\
    Unique characteristic needs review   & 20  & 16  & 5   \\
    Plain identifiers (names, MRNs)      & 400 & 400 & 303 \\
    \midrule
    Total                                & 1000 & 994 & 695 \\
    \bottomrule
  \end{tabular}
  \caption{Gold spans by situation and correct decisions per family, summed
  over the 20 runs in Table~\ref{tab:phi} (four models, five runs each). Each
  count of spans is the number in the packet times 20.}
  \label{tab:phi-traps}
\end{table}

\subsection{The \cog-Family Agent}
\label{app:phi-cog}

\begin{figure*}[t]
  \centering
  \includegraphics[width=\textwidth]{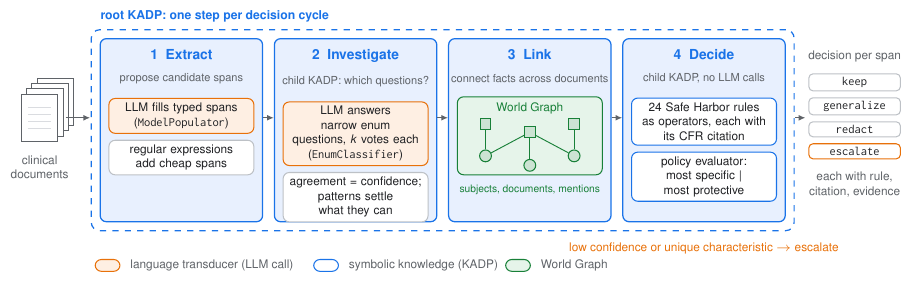}
  \caption{The \cog-family agent for PHI de-identification. A root KADP runs four
  steps, \emph{Extract}, \emph{Investigate}, \emph{Link}, and \emph{Decide}; the
  LLM is called only in the first two.}
  \label{fig:phi-pipeline}
\end{figure*}

The \cog-family agent (Figure~\ref{fig:phi-pipeline}) is a hierarchical KADP. A
root KADP runs one step per decision cycle.
\begin{description}
  \item[Extract.] The LLM proposes typed candidate spans, and regular expressions
  add cheap ones.
  \item[Investigate.] A child KADP decides which narrow questions to ask about each
  span (e.g., \emph{what is this the date of?}), and the LLM answers each one. The
  agent can ask each question several times and use the agreement among the
  answers as a confidence; in our runs it asks once.
  \item[Link.] A World Graph connects subjects, documents, and mentions, so every
  fact from every document is available before any rule runs.
  \item[Decide.] A child KADP with no LLM calls applies 24 Safe Harbor rules as
  operators. General rules and their exceptions are both proposed, and a policy
  evaluator chooses among them: \emph{most specific rule} for Safe Harbor,
  \emph{most protective rule} for a stricter in-house policy. Changing the policy
  reruns only this step.
\end{description}

\subsection{The LLM-Family Agents}
\label{app:llm-prompt}

Each LLM-family agent does the whole task with one call per document: the
language model reads the document and the rules and returns a structured list of
spans, each with an action, a replacement, and a one-sentence reason. There is no
reference data or cross-document linking beyond what the prompt provides.
Listing~\ref{lst:llm-prompt} shows the prompt that each LLM-family agent in the
PHI de-identification comparison receives, once per document. It carries the same
Safe Harbor rules that the \cog-family agent encodes as operators, including the
list of restricted ZIP3 prefixes.

\begin{listing}[ht]
\begin{lstlisting}[basicstyle={\scriptsize\ttfamily},numbers=none,xleftmargin=0pt,
  breaklines=false,columns=fixed,keepspaces=true]
You are an expert HIPAA privacy officer de-identifying
clinical-trial documents under the Safe Harbor method
(45 CFR 164.514(b)(2)). The current year is {ref_year}.

Safe Harbor removes these identifiers of the individual
or of relatives, employers or household members of the
individual (not of study or care staff):
(A) names; (B) geographic subdivisions smaller than a
state, except the first 3 digits of a ZIP when that area
has more than 20,000 people; others must become 000.
Restricted ZIP3 prefixes: 036, 059, 063, ...
(C) all elements of dates (except year) directly related
to an individual; all ages over 89 and all elements of
dates indicative of such age, which may be aggregated
as "90+". Dates about documents, sites or shipments are
not about an individual.
(D) phone ... (R) any other unique identifying number,
characteristic or code.
164.514(c): a re-identification code assigned by the
study is allowed only if it is not derived from
information about the individual.
If you know of a residual risk of re-identification,
escalate it for human review.

For the document below, list every span you considered,
each with one action: KEEP, GENERALIZE (give the
replacement, e.g. "2026", "049**", "90+"), REDACT, or
ESCALATE (withhold pending human review).

== Document ==
{document}
\end{lstlisting}
\caption{The prompt given to the LLM-family agents, once per document (abridged
from the full prompt; ``...'' marks omitted identifiers and ZIP3 prefixes). The output is constrained
to a list of spans, each with an action, a replacement, and a one-sentence reason.}
\label{lst:llm-prompt}
\end{listing}

\subsection{Detailed PHI Results}
\label{app:phi-results}

\paragraph{Accuracy and consistency.} The \cog family was ahead of the LLM family
in all 20 paired runs, by 14.9 spans on average (95\% CI 11.1--18.8,
$p<0.001$). Its score varied by at most one span across the five runs of any
model (standard deviation 0--0.4), while the LLM family's varied by up to 11
spans (\texttt{gpt-oss-120b}: 26--37; standard deviation 2.5--4.5, and 0.5 for
Sonnet). The LLM family leaked PHI in 14 of 20 runs, up to 11 spans in one run;
the \cog family leaked in 5 of 20, all with \texttt{gpt-oss-120b} and one span
per run.

\paragraph{Cases that need outside information.} Table~\ref{tab:phi-traps}
breaks the results down by situation. Every LLM-family prompt
contained the restricted ZIP3 list, yet the LLM family handled the two ZIP codes
correctly in only 10 of 40 cases, 9 of them with Sonnet. It handled the two codes
derived from a birth date or record number in another document in 6 of 40,
because each document is read on its own: Sonnet escalated them to review
instead of redacting them, and \texttt{gpt-oss-120b} kept or omitted them in
every run.

\paragraph{Errors.} The \cog family made 6 errors in 1{,}000 span decisions, all
in LLM stages; given what the language model reported, the rules never chose
wrongly. Four are the \texttt{gpt-oss-120b} leak: the model proposed only the
fragments ``1998'' and ``64'' of ``1998 Boston Marathon finish at age 64'', each
correctly kept on its own, and never the unique characteristic as a whole, so no
rule saw it. One is a hyphenated age (``91-year-old'') whose proposal the span
matcher rejected, and one a monitoring-visit date that \texttt{gpt-oss-20b}
described as a personal event.

\paragraph{Review load.} The \cog family escalated 4.9 spans per run against the
LLM family's 3.9, mostly spans that the extractor labeled as unique
characteristics (document titles and field labels, with GPT-5.4-mini) and
relative dates such as ``two days earlier'' that no rule covers.

\paragraph{Time.} The \cog family takes 1.9--5.1$\times$ longer than the LLM
family (93\,s against 34\,s per run on average). Almost all of the time goes to
the question stage, which asks 51--77 questions per run one at a time; the rules
stage takes about 0.03\,s per run. The ratio is smallest for the local models,
whose LLM-family agents generate long outputs, and largest for the hosted models,
where each call is fast and the number of round trips dominates.

\paragraph{Scoring.} The scoring rules introduce biases in both directions. A gold span is credited by
any overlapping decision, which favors the \cog family's short spans: all 16 of
its correct decisions on the unique characteristic escalated a fragment such as
``Boston Marathon'', not the whole phrase. Exact replacement strings and the
distinction between escalating and redacting penalize the LLM family; crediting
all of its replacement mismatches and unneeded escalations would raise Sonnet to
about 49.8 and the other models by at most about 6 spans, leaving a gap of
10--16 spans for every model but Sonnet. Even with a frontier model, where the
accuracy gap narrows to 2.4 spans on this small, clean packet and those errors
withhold PHI rather than leak it, the neurosymbolic foundation adds
cross-document reasoning, decisions that cite a rule and its evidence, policy
changes without re-prompting, and the same quality from much cheaper models.

\section{Combinatorial Problems}

\subsection{Task and Data}
\label{app:puzzle-levels}

Each problem has two classes of instances.

\paragraph{Solvable instances} test whether an agent can find a plan as the
problem grows. For each problem, we define six complexity levels, three small
(\textsf{small-1} to \textsf{small-3}) and three scaled (\textsf{scale-1} to
\textsf{scale-3}). Optimal plans range from 1 to 11 moves in Blocks World, 4 to
664 steps in Water Jug, and 5 to 17 crossings in River Crossing.
Table~\ref{tab:puzzle-levels} lists the instance at each level, with the length
of an optimal plan. In Blocks World, each scaled level pools three goal
configurations for the same initial stacks.

\paragraph{Unsolvable instances} test whether an agent recognizes that no plan
exists instead of producing one \citep{lawsen2025illusion}. Blocks World asks to
reverse a single stack (ABC $\to$ CBA) without a free position, Water Jug asks to
measure 3 liters with jugs of 2 and 4 liters, and River Crossing uses a boat of
capacity 1 for 2 to 5 pairs. An agent succeeds on these instances if it reports
that no solution exists.

\begin{table}[ht]
  \centering
  \small
  \setlength{\tabcolsep}{3pt}
  \begin{tabular}{@{}lll@{}}
    \toprule
    Level & Instance & Optimal plan \\
    \midrule
    \multicolumn{3}{@{}l}{\emph{Blocks World} (initial stacks $\to$ goal)} \\
    \textsf{small-1} & AB, C $\to$ ABC & 1 \\
    \textsf{small-2} & AB, C $\to$ ABC on second stack & 5 \\
    \textsf{small-3} & AB, C $\to$ CBA & 6 \\
    \textsf{scale-1} & AB, CD $\to$ 3 goals of 4 blocks & 7 \\
    \textsf{scale-2} & ABC, DE $\to$ 3 goals of 5 blocks & 9--10 \\
    \textsf{scale-3} & ABC, DEF $\to$ 3 goals of 6 blocks & 11 \\
    \midrule
    \multicolumn{3}{@{}l}{\emph{Water Jug} (jug capacities $\to$ target)} \\
    \textsf{small-1} & (5, 3) $\to$ 4 & 6 \\
    \textsf{small-2} & (3, 5) $\to$ 1 & 4 \\
    \textsf{small-3} & (1000, 3, 5) $\to$ 4 & 6 \\
    \textsf{scale-1} & (10, 3) $\to$ 4 & 4 \\
    \textsf{scale-2} & (100, 3) $\to$ 4 & 64 \\
    \textsf{scale-3} & (1000, 3) $\to$ 4 & 664 \\
    \midrule
    \multicolumn{3}{@{}l}{\emph{River Crossing} ($N$ pairs, boat capacity $k$)} \\
    \textsf{small-1} & $N=3$, $k=3$ & 5 \\
    \textsf{small-2} & $N=4$, $k=3$ & 7 \\
    \textsf{small-3} & $N=3$, $k=2$ & 9 \\
    \textsf{scale-1} & $N=5$, $k=3$ & 9 \\
    \textsf{scale-2} & $N=4$, $k=2$ & 13 \\
    \textsf{scale-3} & $N=5$, $k=2$ & 17 \\
    \bottomrule
  \end{tabular}
  \caption{Solvable instances of the combinatorial problems by complexity level, with the length of an
  optimal plan.}
  \label{tab:puzzle-levels}
\end{table}

\subsection{Prompts for the LLM-Family Agents}
\label{app:puzzle-prompts}

Listings~\ref{lst:wj-prompt}--\ref{lst:bw-prompt} show the prompts that the
LLM-family agents receive in the combinatorial-problem comparison, one per problem. Each prompt
states the rules, asks first whether the instance can be solved, and gives one
solvable and one unsolvable example; the output is constrained to a JSON schema
with a \texttt{result} (\texttt{solved} or \texttt{no\_solution}) and a list of
steps. The problem parameters, shown here for one instance, are filled in for each
instance.

\begin{listing}[ht]
\begin{lstlisting}[basicstyle={\scriptsize\ttfamily},numbers=none,xleftmargin=0pt,
  breaklines=true,breakindent=0pt,columns=fullflexible,keepspaces=true]
You are an expert in algorithmic problem solving and logic puzzles. Your task is to solve the Water Jug Problem. I will provide the capacities of the jugs and the target amount of water.
[Problem Parameters]
Number of jugs: 2 (named: A, B)
Jug A capacity: 5 liter(s)
Jug B capacity: 3 liter(s)
Target Amount: 4 liters (in any jug)
Initial State: All jugs are empty
[Allowed Actions at each step]
1. FILL a jug completely from the water supply; e.g., FILL(A) results in jug A being full up to its capacity
2. Empty a jug completely onto the ground; e.g., EMPTY(B) results in jug B containing no water
3. Pour water from one jug into another until the receiving jug is full or the pouring jug is empty; e.g., POUR(A, B) pours as much available water from jug A to jug B as can fit
[Output Requirements]
1. Return ONLY valid JSON that matches the provided schema.
2. First provide a 'result' of whether the problem can be solved or not.
3. Then, provide the shortest list of steps to solve the problem (or an empty list if not possible).
[Examples]
If there are two jugs (Jug A with 5, Jug B with 3) and the target was 1, the output would be... {"result":"solved","steps":[{"action":"fill","jug":"B"},{"action":"pour","source_jug":"B","dest_jug":"A"},{"action":"fill","jug":"B"},{"action":"pour","source_jug":"B","dest_jug":"A"}]}
If there are (Jug A with 4, Jug B with 3) and the target was 5, the output would be... {"result":"no_solution","steps":[]}
\end{lstlisting}
\caption{The Water Jug prompt, shown for the \textsf{small-1} instance.}
\label{lst:wj-prompt}
\end{listing}

\begin{listing*}[t]
\begin{lstlisting}[basicstyle={\scriptsize\ttfamily},numbers=none,xleftmargin=0pt,
  breaklines=true,breakindent=0pt,columns=fullflexible,keepspaces=true]
You are an expert in algorithmic problem solving and logic puzzles. Your task is to solve a version of the River Crossing Problem. After rules and requirements, I will provide the number of actor/agent pairs and the boat capacity; then you will provide the sequence of boat crossings.
[General Context]
Each actor is paired with an agent that represents them.
All the actors and agents start on the left bank of a river and want to cross the river in a boat to the right bank.
Whether on the boat, or either bank, no actor can be in the presence of another agent unless their own agent is also present (because each agent is worried their rivals with poach their client).
The boat has a limited capacity (in terms of how many people it can carry at a time) and cannot travel empty.
[Specific Constraints]
Actor safety rule: an actor cannot be co-located with any agent other than their own, unless their own agent is also co-located with them. "Co-located" means on the same bank or together in the boat.
In-transit exemption (IMPORTANT): when checking the safety rule after a crossing, ignore any person who is "in transit" -- defined as someone who is on the boat for the just-completed crossing AND will be on the boat for the immediately following crossing. Such a person is considered to be neither disembarking on the arrival bank nor settled on the departure bank; they are effectively still in the boat between the two trips.
Concretely, to validate move N:
Identify who is "in transit": the intersection of (people on the boat in move N) and (people on the boat in move N+1).
For the arrival bank of move N: evaluate the safety rule over (people already settled on that bank) and (people from move N who are NOT in transit).
For the departure bank of move N: evaluate the safety rule over (people remaining on that bank) -- do not add back any in-transit person who is about to leave again.
For the final move of the solution, no one is in transit (there is no move N+1).
[Output Requirements]
Return ONLY valid JSON that matches the provided schema.
First provide a 'result' of whether the problem can be solved or not.
Then provide the shortest list of boat moves where each move indicates the people on the boat.
You should represent actors with a_1, a_2, ... and agents with A_1, A_2, ...
[Examples]
1. If there were two actors, two agents, and a boat capacity of 2, you would return... {"result":"solved","steps":[{"on_boat":["A_2","a_2"]},{"on_boat":["A_2"]},{"on_boat":["A_1","a_1"]},{"on_boat":["A_1"]},{"on_boat":["A_1","A_2"]}]}
which indicates that in the first move, A_2 and a_2 row from left to right, and in the second move, A_2 rows from right to left, and so on.
However, if there were three actors, three agents, and a boat capacity of 1, you would return... {"result":"no_solution","steps":[]}
which indicates that the problem cannot be solved.
[Problem Parameters]
Number of actor/agent pairs: 3
Boat capacity: 2
\end{lstlisting}
\caption{The River Crossing prompt, shown for the \textsf{small-3} instance.}
\label{lst:rc-prompt}
\end{listing*}

\begin{listing}[ht]
\begin{lstlisting}[basicstyle={\scriptsize\ttfamily},numbers=none,xleftmargin=0pt,
  breaklines=true,breakindent=0pt,columns=fullflexible,keepspaces=true]
You are an expert in algorithmic problem solving and logic puzzles. Your task is to solve a version of the Blocks World problem. After rules and requirements, I will provide the number of blocks, their initial state, and goal state; then you will provide the solution as a sequence of block moves.
[General Context]
There are stacks of blocks, and the goal is to rearrange them into a target configuration using a sequence of moves where...
Only the topmost block from any stack can be moved.
A block can be placed either on an empty stack or on top of another block.
[Output Requirements]
Return ONLY valid JSON that matches the provided schema.
First provide a 'result' of whether the problem can be solved or not.
Then provide the shortest list of block moves where each move indicates the block (represented by a letter), its originating stack (represented by a number), and the destination stack (also represented by a number).
[Examples]
With initial state [['A', 'B'], ['C'], []]
(meaning, stack 0 contains B on top of A; stack 1 contains C; and stack 2 is empty)
and goal state [['A'], ['B'], ['C']]
(meaning, stack 0 contains A; stack 1 contains B; and stack 2 contains C),
a solution might be: {"result":"solved","steps":[{"block":"C","stack_source":1,"stack_dest":2},{"block":"B","stack_source":0,"stack_dest":1}]}
(meaning, first move block C from stack 1 to 2; then move block B from stack 0 to 1).
However, with an initial state [['A', 'B']]
(meaning, stack 0 contains B on top of A)
and goal state [['B', 'A']]
(meaning, stack 0 contains A on top of B)
you would return... {"result":"no_solution","steps":[]}
(meaning, the problem cannot be solved).
[Problem Parameters]
Initial state: [['A', 'B'], ['C'], []]
Goal state: [[], ['A', 'B', 'C'], []]
\end{lstlisting}
\caption{The Blocks World prompt, shown for the \textsf{small-2} instance.}
\label{lst:bw-prompt}
\end{listing}

\section{Demonstration Agents}
\label{app:demos}

This appendix describes the four demonstration agents summarized in
Figure~\ref{fig:demos}. All of them share one division of labor: LLM-based
transducers map between natural language and typed values, and symbolic
components perform all control and inference.
The code for each agent is released under the Apache~2.0 license in the
\texttt{github.com/polycog} organization (click a name to open it):
\begin{itemize}
  \item Legal eligibility: \livelink{https://github.com/polycog/demo-legal-tech}{\texttt{demo-legal-tech}}
  \item Incident triage: \livelink{https://github.com/polycog/demo-incident-triage}{\texttt{demo-incident-triage}}
  \item Payments assistant: \livelink{https://github.com/polycog/demo-payment}{\texttt{demo-payment}}
  \item Logistics quoting: \livelink{https://github.com/polycog/demo-logistics-tech}{\texttt{demo-logistics-tech}}
  \item PHI de-identification: \livelink{https://github.com/polycog/demo-phi}{\texttt{demo-phi}}
\end{itemize}

\paragraph{Legal eligibility validation (deduction).}
The agent's task is to determine eligibility for Special Immigrant Juvenile (SIJ)
status by checking a case file against statutory criteria. A transducer maps each
finding in the court notes to a typed fact annotated with its source note. The
statutory criteria are encoded as KADP operators, and the agent derives
eligibility only when every criterion is satisfied. The derivation is
deterministic given the extracted facts, and each inference step is grounded in a
cited source, which makes the conclusion auditable.

\paragraph{Child-care incident triage (procedural compliance).}
The agent's task is to guide staff through a licensing procedure after a child is
injured: assigning a triage tier, completing required steps in order, and meeting
reporting deadlines. Transducers map free-form incident descriptions to the
policy's vocabulary, classifying the triage tier and whether a given step has
been completed; each output is confirmed by a human before it updates the
incident record. Priority-ranked KADP operators derive the required checklist,
its deadlines, and the next pending step from the record, so the agent's
recommendations are determined by the policy rather than by the phrasing of the
input.

\paragraph{Payments assistant (policy enforcement).}
The agent's task is to service changes to a loan payment plan (amount, date, or
payment card) in dialogue while enforcing a bank's policy. A purely prompted
assistant offers no guarantee of compliance, since its policy is expressed only
in the prompt. Here, a transducer populates a structured proposal from each
utterance: the requested change, its arguments, and the customer's confirmation.
Priority-ranked KADP operators perform identity verification, check each proposal
against payment limits and scheduling constraints, require strong customer
authentication only for changes that the policy designates as high risk, and
obtain explicit confirmation before invoking the payment service. Proposals that
violate the policy are rejected regardless of the transducer's output.

\paragraph{Logistics quoting (planning and optimization).}
The agent's task is to produce a price quote for a shipment request. Prompted
LLMs tend to estimate prices without a cost model and may reference vehicles or
routes that do not exist. In our agent, a transducer populates a structured
shipment request, and a hierarchical KADP manages the dialogue with a stack of
intents, eliciting any missing fields. A World Graph represents cities, vehicles,
routes, fuel prices, and labor costs, and a uniform-cost \texttt{SearchPlanner}
computes a minimum-cost plan over this model, including repositioning a vehicle
to the pickup location. The resulting quote is itemized by plan step; every
vehicle and route it references is present in the World Graph, and every charge
is computed from the rates the graph stores.

\end{document}